\RequirePackage{fix-cm}
\documentclass[letterpaper]{article} 
\usepackage[preprint]{aaai2027} 
\usepackage[hyphens]{url} 
\usepackage{graphicx} 
\def\UrlFont{\rm} 
\usepackage{natbib} 
\usepackage{caption} 
\usepackage{booktabs}
\usepackage{amsmath}
\usepackage{colortbl}
\definecolor{tblhead}{gray}{0.87}
\definecolor{tblhi}{gray}{0.94}
\usepackage{multirow}
\usepackage{tabularx}
\usepackage{array}
\usepackage{enumitem}

\title{Anchoring Meaning, Controlling Linguistic Realization: Healthy-Control Mixing for Wernicke-Associated Transcript Generation}
\author{
    Yuming Zhuang,
    Jingyu Zhang,
    Lingxi Fan\corresponding
}
\affiliations{
    Hangzhou International Innovation Institute, Beihang University
}

\begin{document}
\maketitle

\begin{abstract}
Controlled pairs of healthy and aphasic responses to the same question are useful for testing clinical NLP tools and building teaching examples in speech-language pathology (SLP), without recording new patients for every scenario. However, making a language model merely sound aphasic is not real control. A model can fake disfluency simply by dropping key facts or drifting off topic. To evaluate both meaning and style separately, we formulate \textbf{paired conditional control}: given one interviewer question, the model generates both a healthy-control (H) response and a Wernicke-labeled (W) response. Under strictly matched LoRA training budgets, we find a counterintuitive result: replacing 20\% of W training data with H data (W:H=4:1, the strongest of our three tested ratios) outperforms 100\% W-only training on W generation itself. On held-out speakers, Mix 4:1 raises W BERTScore F1 by +.044, paired content preservation by +.038, and condition separation by +.107. It also beats a matched-budget W/W control and replicates across LLaMA~3~8B, Qwen3.5-9B, and Ministral-8B. Blinded SLPs likewise rate Mix 4:1 outputs higher in semantic accuracy, closer to authentic W speech patterns, and lower in potential harm. These findings support semantic anchoring as a working hypothesis, where H and W denote text-only corpus streams rather than personal diagnoses. Our code is released at \mbox{\url{https://github.com/victorabao5280695-del/Wernicke-Mixing}}\rlap{.}
\end{abstract}

\section{Introduction}

Aphasia, which most often occurs after a stroke, makes everyday conversation difficult \cite{engelter2006epidemiology,brady2016speech}. To study how aphasia changes spoken language, researchers widely rely on AphasiaBank interviews and CHAT transcripts \cite{macwhinney2011aphasiabank,fromm2020aphasiabank}. In transcripts labeled as Wernicke's aphasia, speech often stays fluent on the surface, yet contains word substitutions (paraphasias), invented words (neologisms), repeated phrases, and fewer key facts \cite{Fergadiotis2016Algorithmic43,Fromm2024Automated34,Tsiwah2024Semanticbased3,Khanna2024A38}. Generating controlled examples of such text can help two practical workflows. First, it supports behavioral stress tests for clinical NLP tools, similar to CheckList \cite{ribeiro2020beyond}, allowing developers to check whether a concept extractor still recovers the same facts when phrasing shifts from typical speech to Wernicke-associated speech. Second, it can supply expert-reviewed teaching cases for speech-language pathology (SLP) trainees without recording new patients for every topic.

\begin{figure}[t]
  \centering
  \includegraphics[width=\columnwidth]{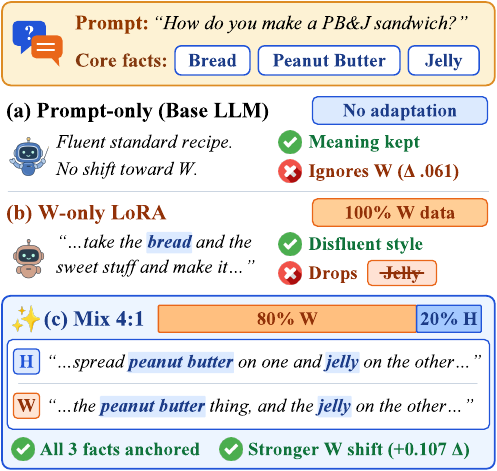}
  \caption{Paired conditional control on the sandwich question. The prompt-only model gives a standard recipe under W. W-only LoRA omits jelly. Replacing 20\% of W training turns with healthy-control (H) turns at the same training budget allows Mix 4:1 to name all three ingredients in both responses while changing the phrasing under W. Figure~\ref{fig:responses} gives the paired responses from both LoRA models.}
  \label{fig:teaser}
\end{figure}

Recent large language models can infer intended meaning and rewrite speech in context \cite{adikari2025reconstructing,Vaals2025Generating6,gupta2025mainconcept}. Figure~\ref{fig:teaser} shows two ways a model can miss the goal of controlled generation. The interviewer asks how to make a peanut butter and jelly sandwich. Under the W condition, the prompt-only model gives a standard recipe with little change in phrasing. W-only LoRA shifts the wording but loses key facts. Its reply begins, ``Well, you take the bread and the sweet stuff and make it, you know, like that.'' The phrase ``the sweet stuff'' leaves the listener to infer that the speaker means jelly. Peanut butter goes unmentioned, so a reader following the instructions would miss a central ingredient.

To catch both failure modes, we frame the task as \textbf{paired conditional control}. For each test interviewer turn, the model produces one healthy-control (H) reply and one Wernicke-labeled (W) reply. Keeping the question identical fixes what facts must be communicated (content preservation), while switching the label isolates how those facts are expressed (condition realization). Importantly, pairing is only needed at evaluation and use time, not during training. \textbf{Training does not require parallel H and W answers to the same question}; it simply mixes ordinary single-condition interview turns. Throughout this paper, H and W refer to text-only AphasiaBank corpus streams rather than personal diagnoses, because transcripts do not capture comprehension, prosody, or gesture \cite{Lee2023Learning24}.

Training under this paired-control setup produces a surprising result. When we keep the total training budget identical (same processed tokens and same optimizer updates), replacing 20\% of the Wernicke training data with healthy-control data (W:H=4:1) yields stronger Wernicke-conditioned text than training 100\% on Wernicke data.

Why does seeing fewer Wernicke examples improve Wernicke-style generation? Our working hypothesis is \textbf{contrastive semantic anchoring}. When a model trains only on W transcripts, it learns Wernicke-associated speech habits but never sees what a clear, intact answer to an interviewer looks like. As a result, it easily confuses what to say with how to say it. Mixing H and W turns under the shared task of answering an interviewer gives the model an explicit reference: H examples show which core facts should remain intact, while W examples show how the wording should shift. To rule out simpler explanations such as generic data mixing or prompt artifacts, we pair budget-matched ratio tests with a matched-budget W/W two-stream control and label-corruption checks. We further test whether the gain holds across three model families and in blinded SLP evaluations.

In summary, we make three main contributions:
\begin{enumerate}
\item \textbf{Paired evaluation framework:} We formulate Wernicke-associated transcript generation as paired conditional control on the same interviewer turn, separating meaning preservation from linguistic shift.
\item \textbf{Counterintuitive mixing result and mechanism checks:} Under strictly matched budgets, healthy-control mixing (strongest at W:H=4:1 among the three tested ratios) improves semantic accuracy, content preservation, and condition separation on LLaMA~3~8B, Qwen3.5-9B, and Ministral-8B. It consistently outperforms W-only LoRA, a matched-budget W/W control, and label-corruption baselines.
\item \textbf{Expert validation and clear scope:} We combine automatic checks with five transcript-visible speech patterns and blinded SLP ratings on semantic adequacy, pattern match, and potential harm, defining a clear non-clinical boundary for this task.
\end{enumerate}

\begin{figure*}[t]
  \centering
  \includegraphics[width=\textwidth]{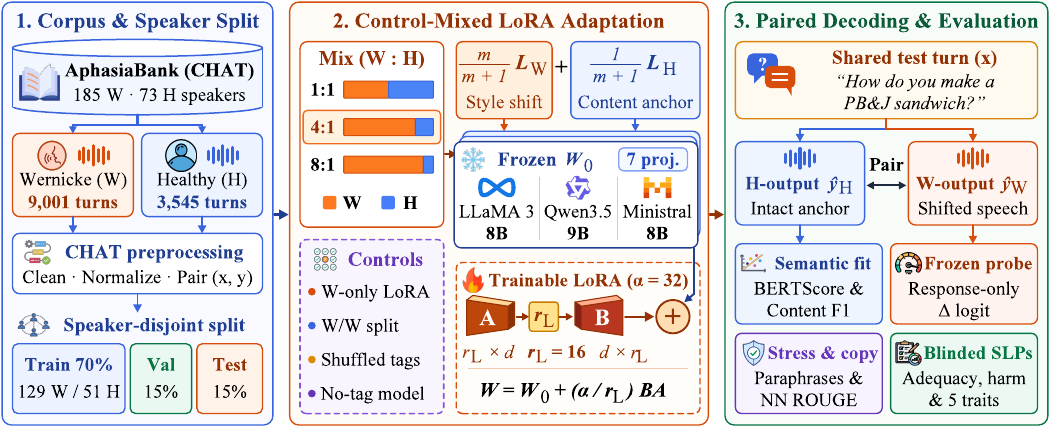}
  \caption{Paired corpus conditioning separates content preservation from linguistic realization. H and W transcripts are cleaned, split by speaker, and used for budget-matched LoRA adaptation. At evaluation, the same interviewer turn is decoded under both H and W conditions to test semantic fidelity, condition separation, robustness, and blinded SLP ratings.}
  \label{fig:pipeline}
\end{figure*}

\section{Related Work}

\subsection{Transcript-Visible Dimensions of Aphasic Discourse}

Standardized AphasiaBank interviews and CLAN tools allow researchers to compare aphasic discourse consistently across speakers \citep{MacWhinney2010Automated29,macwhinney2011aphasiabank,Forbes2012AphasiaBank28,MacWhinney2016AphasiaBank31}. Prior work measures conveyed content using Main Concepts, CoreLex, and correct information units \citep{fromm2020aphasiabank,Dalton2015CoreLexicon39,Dalton2022Validation33,Liu2023Automation32,gupta2025mainconcept}, and tracks fluency and semantic cohesion beyond simple word overlap \citep{Fromm2024Automated34,Khanna2024A38,Riccardi2024Discourse35}.

Using these features, computational models can predict aphasia subtypes, severity, and paraphasias from text \citep{Adams2017Target41,Fergadiotis2016Algorithmic43,Zavaleta2025Using37}. Pretrained language models capture helpful lexical signals, although accuracy varies across subtypes and languages \citep{Cong2024Clinical1,cong2024aphasia}, and Wernicke-focused studies highlight looser local coherence and atypical word choice \citep{Tsiwah2024Semanticbased3,Zande2026From8}. Because transcripts leave out audio, prosody, and gesture, transcription errors also limit what text alone can reveal \citep{Le2018Automatic42,Sanguedolce2024When48}. Overall, these studies describe aphasic text well, but they analyze existing transcripts rather than testing controlled generation.

\subsection{Language Generation for Aphasia-Related Research and Support}

Most generative studies in aphasia aim to assist speakers by predicting target words, repairing impaired turns, completing fragments, or drafting editable summaries \citep{Salem2023Automating19,Kim2024Intended18,Perez2024Beyond20,adikari2025reconstructing,Vaals2025Generating6,gupta2025mainconcept}. Research on augmentative communication also stresses that speakers must remain in control of their message \citep{Mao2025Design17}.

A newer line of work moves in the opposite direction by generating aphasia-like text or testing whether LLMs exhibit aphasic errors. Recent studies prompt LLMs to produce picture descriptions \citep{Pittman2025Towards16} or agrammatic utterances for classifier training \citep{Cong2026Evaluating7}, measure text-visible deficits with the TAB benchmark \citep{Roll2026The10}, and compare model behavior with human aphasia groups \citep{Watanabe2025Comparison4}. However, none of these studies test whether one model can preserve the core answer to an interviewer while changing how that answer is expressed.

\subsection{Evaluating Content Preservation and Condition Control}

Work on text style transfer evaluates three separate goals: attribute change, meaning preservation, and naturalness \citep{jin2022styletransfer,mir2019evaluating}. Aphasic speech differs from healthy speech in more than surface style, involving word choice, fluency, and local coherence, yet the same evaluation split remains useful. Under low-resource fine-tuning, models often rely on easy cues rather than real control \citep{krishna2022lowresource}, and prompt sensitivity or training-data copying can inflate scores \citep{chatterjee2024posix,carlini2021extracting}. Single-reference scores such as BERTScore \citep{zhang2020bertscore} measure similarity to one reference reply, whereas paired decoding directly tests whether core meaning survives a switch in condition.

\subsection{Expert Evaluation and Responsible Scope}

Automatic metrics often miss problems that clinicians notice right away. PATIENT-$\psi$ combines simulated patients with clinician review \citep{wang2024patientpsi}, yet recent audits show that LLM standardized patients can mimic surface topics while misrepresenting real patient attitudes \citep{Hoang2026StandardisedPatients}, and psychotherapy simulators still produce unsupported feedback in more than half of plausible replies \citep{Montesano2026MostlyGrounded}. Co-design studies with people with aphasia similarly emphasize verification and user agency \citep{Mao2025Design17}. For these reasons, we evaluate semantic adequacy, pattern match, and potential harm directly with practicing SLPs.

\section{Methodology}

\subsection{Task Formulation}

Let $x$ be an interviewer turn, $c\in\{H,W\}$ the requested corpus stream, and $y$ the speaker's reply. The model generates
\begin{equation}
    \hat{y}=f_{\theta}(x,c).
\end{equation}
Here $x$ determines what question must be answered, while $c$ specifies whether the reply should follow healthy-control (H) or Wernicke-labeled (W) speech patterns.

We evaluate every model along three axes: (1)~reference similarity to the authentic reply for stream $c$, (2)~paired content preservation between $\hat{y}_{H}=f_{\theta}(x,H)$ and $\hat{y}_{W}=f_{\theta}(x,W)$ generated for the same question, and (3)~condition separation measured by a frozen response-only classifier. To compute paired content preservation, we remove function words, fillers, transcript tags, and immediate repetitions, then calculate content-word F1 between the two replies. Because word overlap alone cannot detect every negation or role reversal, we interpret it alongside BERTScore, condition separation, and blinded SLP ratings.

Checking content preservation and condition separation together exposes both failure modes. High preservation with low separation shows that the model ignored the condition, whereas high separation with low preservation shows that it faked disfluency by dropping or altering key facts. Good control must improve both axes together.

\subsection{Healthy-Control Mixing}

A model trained only on W transcripts learns Wernicke speech habits but never sees an intact answer to the interviewer's question. To supply that anchor, we mix healthy-control turns $\mathcal{D}_{H}$ with Wernicke turns $\mathcal{D}_{W}$, using conditional next-token losses $\mathcal{L}_{H}$ and $\mathcal{L}_{W}$. At a W:H sampling ratio of $m{:}1$, mixed fine-tuning minimizes
\begin{equation}
\mathcal{L}_{\mathrm{mix}}
=
\frac{m}{m+1}\mathcal{L}_{W}
+
\frac{1}{m+1}\mathcal{L}_{H},
\end{equation}
where $m\in\{1,4,8\}$, while W-only LoRA trains only on $\mathcal{D}_{W}$. In plain terms, for every $m$ Wernicke turns, the model sees one healthy-control turn while the total training budget stays fixed. As explained in Section~1, training uses ordinary single-condition turns and never needs parallel H and W answers to the same prompt.

We adapt each backbone with LoRA \citep{hu2021lora}, keeping the base weights $W_{0}$ frozen and learning a small low-rank update
\begin{equation}
    W = W_{0} + \frac{\alpha}{r_{\mathrm{L}}}BA,
\end{equation}
with $r_{\mathrm{L}}=16$ and $\alpha=32$. All LoRA variants share the exact same parameter count, target layers, and optimizer steps, ensuring that performance differences come from the data mixture rather than extra compute.

\subsection{Model Pipeline}

Figure~\ref{fig:pipeline} brings data preparation, LoRA training, and paired evaluation together. After CHAT transcript cleaning and speaker-disjoint splitting, every locked-test interviewer turn is decoded under both H and W conditions. One detail is essential for fair evaluation: the response-only classifier is trained once on authentic H and W replies, frozen before any generator is tested, and given only the generated response text, never the prompt or condition tag. Hiding the prompt stops the classifier from relying on wording cues and ensures it scores separation solely from the generated language.

\section{Experiments}

\subsection{Experiment Setup}

We select model checkpoints on validation data and evaluate on the locked test set only once. To prevent speakers with long interviews from dominating the results, we first average scores within each speaker, then give each speaker equal weight.

Reference similarity is measured with BERTScore F1 using RoBERTa-large (without IDF weighting or baseline rescaling). Our frozen response-only probe is a standard L2-regularized logistic regression classifier over word unigram and bigram TF-IDF features (with balanced class weights), tuned on validation data and shared across all models. In addition to the main test split, we check prompt stability across four rewordings, evaluate picture-description and procedural-narrative subsets separately, and audit memorization via exact training matches and nearest-neighbor ROUGE-L. Finally, two licensed SLPs independently and blindly rate 240 generated texts on 1--5 scales (semantic adequacy, pattern match, and potential harm) and mark five binary linguistic features across 300 texts (the 240 generated outputs plus 60 matched authentic W references).

Our primary comparison tests Mix 4:1 against budget-matched W-only LoRA using paired speaker-level scores. We measure rater agreement with the two-way absolute-agreement ICC.

\subsection{Datasets}

We extract CHAT transcripts from 185 Wernicke-labeled speakers and 73 healthy controls in AphasiaBank, pairing each interviewer turn with the speaker's reply. Because individual speakers have distinct verbal habits, we split strictly by speaker (70\% train, 15\% validation, and 15\% test within each stream; Table~\ref{tab:data-flow}). This guarantees that no speaker appears in more than one split, preventing the model from memorizing individuals.

\begin{table}[t]
\centering
\small
\setlength{\tabcolsep}{2.5pt}
\begin{tabular}{lcccc}
\toprule
\rowcolor{tblhead}
\multicolumn{1}{c}{\cellcolor{tblhead}\textbf{Stream}} & \textbf{Train} & \textbf{Val.} & \textbf{Test} & \textbf{Total} \\
\midrule
Wernicke (W) & 129 / 6,284 & 28 / 1,312 & 28 / 1,405 & 185 / 9,001 \\
Healthy (H) & 51 / 2,476 & 11 / 521 & 11 / 548 & 73 / 3,545 \\
\bottomrule
\end{tabular}
\caption{Participant-disjoint corpus splits (Speakers / Turns after transcript filtering). Keeping every speaker inside a single split prevents speaker leakage.}
\label{tab:data-flow}
\end{table}

\begin{figure*}[t]
  \centering
  \includegraphics[width=\textwidth]{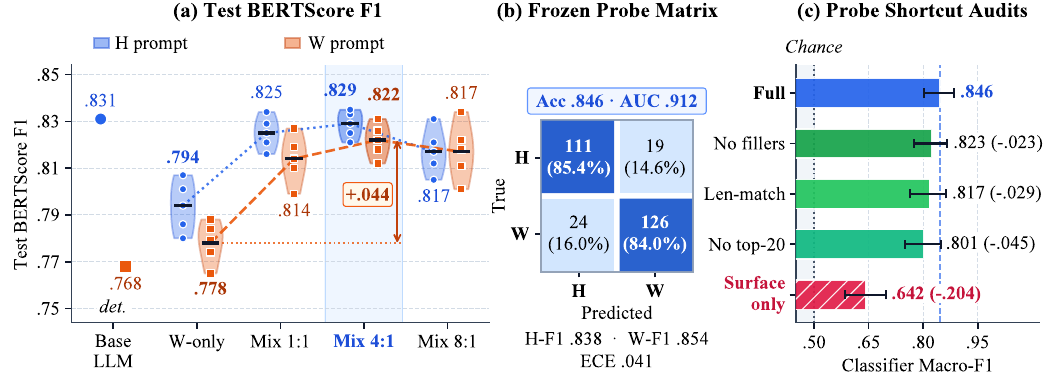}
  \caption{Mix 4:1 pairs strong semantic fidelity with robust, non-shortcut condition separation. (a)~Test BERTScore F1 distributions. Dots and squares mark individual runs, and horizontal bars mark means. The base LLM is deterministic. (b)~Frozen response-only probe confusion matrix on the fixed diagnostic subset (accuracy .846, AUROC .912). (c)~Shortcut audits showing macro-F1 stays high after removing fillers, matching lengths, or dropping top-20 weighted n-grams, whereas surface cues alone fall sharply.}
  \label{fig:confirmatory-diagnostics}
\end{figure*}

\subsection{Baselines}

We evaluate five adaptation methods alongside three diagnostic controls. The five methods are \textbf{Base LLM} (zero-shot), \textbf{Four-shot ICL} (two H and two W examples with frozen weights), \textbf{Soft prompt} (32 trainable virtual tokens on the 4:1 mix), \textbf{W-only LoRA} (our matched-budget baseline), and \textbf{Mixed LoRA} at W:H ratios of 1:1, 4:1, and 8:1.

The three controls test why healthy-control mixing works. \textbf{Shuffled labels} keeps the same 4:1 data mix but randomly scrambles H and W tags. \textbf{No condition tag} removes condition tags during training, checking whether test prompt wording alone causes the shift. Most importantly, our \textbf{matched-budget W/W control} splits W data into two stratified pseudo-streams (balanced by speaker, task, and length) under the exact same budget (6.18M tokens, 5,480 updates). This tests whether simply splitting training data into any two streams produces the same gain.

\subsection{Implementation Details}

Our main experiments adapt LLaMA~3~8B Instruct \citep{dubey2024llama3}. To confirm that the effect is not specific to one model family, we also compare W-only LoRA and Mix 4:1 on \textbf{Qwen3.5-9B} and \textbf{Ministral-8B} using the exact same speaker-disjoint splits. LoRA adapts all seven attention and MLP projections ($r_{\mathrm{L}}=16$). Every trainable model processes 6.18M tokens over 5,480 updates and decodes greedily (temperature 0, up to 256 new tokens). In our primary runs, training uses the original corpus instruction while evaluation uses neutral prompt wording without diagnostic labels; additional checks with fully neutral training and testing prompts, matched diagnostic prompts, and opaque tokens show consistent results.

\begin{table*}[!t]
  \centering
  \centering
\small
\setlength{\tabcolsep}{5.0pt}
\begin{tabular}{lcccccc}
\toprule
\rowcolor{tblhead}
& \textbf{H BERT.} & \textbf{W BERT.} & \textbf{Content} & \textbf{Condition} & \textbf{Classifier} & \textbf{Exact} \\
\rowcolor{tblhead}
\multicolumn{1}{c}{\cellcolor{tblhead}\multirow{-2}{*}{\textbf{Method}}} & \textbf{F1 $\uparrow$} & \textbf{F1 $\uparrow$} & \textbf{F1 $\uparrow$} & \textbf{$\Delta$ logit $\uparrow$} & \textbf{macro-F1 $\uparrow$} & \textbf{match $\downarrow$} \\
\midrule
Base LLM & .831 & .768 & \textbf{.842} & .061 & .562 & \textbf{.004} \\
Four-shot ICL & \textbf{.834} & .786 & .833 & .174 & .641 & .006 \\
Soft prompt (32 tokens) & .825 & .807 & .819 & .286 & .731 & .010 \\
W-only LoRA (matched) & .794 & .778 & .788 & .314 & .746 & .019 \\
Mix 1:1 LoRA & .825 & .814 & .815 & .382 & .801 & .010 \\
\rowcolor{tblhi}
\textbf{Mix 4:1 LoRA} & .829 & \textbf{.822} & .826 & \textbf{.421} & \textbf{.846} & .008 \\
Mix 8:1 LoRA & .817 & .817 & .820 & .405 & .834 & .009 \\
\midrule
Shuffled labels (4:1) & .808 & .783 & .801 & .122 & .603 & .012 \\
No condition tag (4:1) & .819 & .795 & .808 & .096 & .574 & .011 \\
\bottomrule
\end{tabular}
\caption{Healthy-control mixing improves semantic fidelity and condition control under matched training budgets. Test scores are participant-level means, averaged over five training seeds for adapted systems. Arrows indicate whether higher or lower values are better.}
\label{tab:main-benchmark}
\end{table*}

\section{Results and Linguistic Analysis}

\subsection{Healthy-Control Mixing Improves Semantic Fidelity}

Replacing 20\% of Wernicke training data with healthy-control data makes Wernicke-conditioned outputs more faithful, not less. Table~\ref{tab:main-benchmark} and Figure~\ref{fig:confirmatory-diagnostics}(a) show that Mix 4:1 achieves the highest W BERTScore F1 among the three tested ratios (.822), outperforming budget-matched W-only LoRA by +.044 on W and +.035 on H.

The baseline rows explain what goes wrong without mixing. Base LLM and four-shot ICL answer clearly on H (.831 and .834), yet barely shift when asked for W ($\Delta$ logit .061 and .174). W-only LoRA goes to the opposite extreme: it raises condition separation to .314, but pulls H BERTScore down to .794 and paired content F1 down to .788. Adding H turns restores semantic accuracy on both streams while pushing W fidelity even higher.

\begin{figure*}[t]
  \centering
  \includegraphics[width=\textwidth]{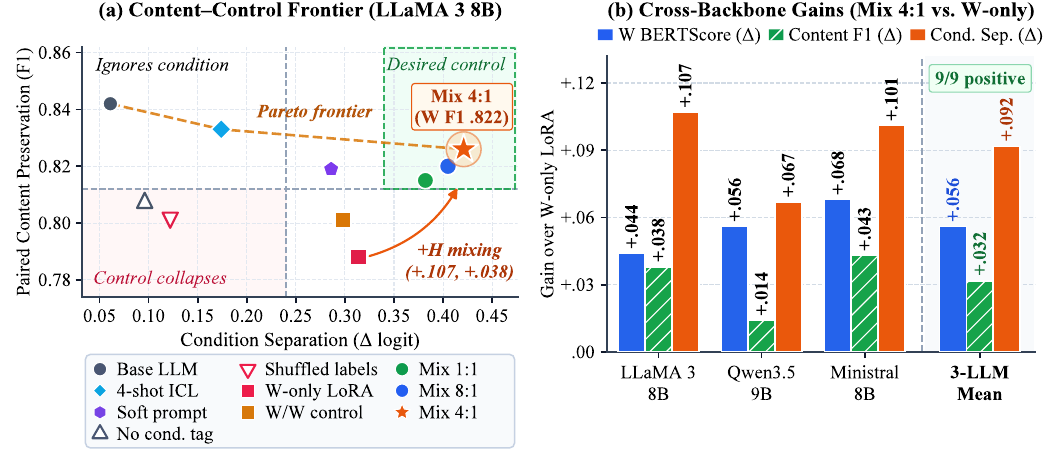}
  \caption{Healthy-control mixing resolves the content--control trade-off and generalizes across model families. (a) On LLaMA~3~8B, prompt-only baselines sit at top-left (ignoring the condition), label-corruption controls collapse at bottom-left, and W-only LoRA trades away content to gain separation; adding H data pushes the model into the desired top-right region. (b) Under identical splits and budgets, Mix 4:1 delivers positive gains over W-only LoRA on all three core metrics across LLaMA~3~8B, Qwen3.5-9B, and Ministral-8B.}
  \label{fig:tradeoff-backbones}
\end{figure*}

\subsection{Mix 4:1 Improves the Content--Control Trade-off}

Importantly, Mix 4:1 does not gain stronger Wernicke styling by sacrificing meaning; it improves both dimensions at the same time. In Figure~\ref{fig:tradeoff-backbones}(a) and the top two rows of Table~\ref{tab:stress-tests-main}, Mix 4:1 beats W-only LoRA by +.038 on paired content preservation and +.107 on condition separation. This places Mix 4:1 directly in the desired top-right region, whereas Base LLM and four-shot ICL remain stuck at the top-left.

In Figure~\ref{fig:confirmatory-diagnostics}(b)--(c), the frozen classifier distinguishes H and W outputs from Mix 4:1 with .846 macro-F1, and remains accurate after removing fillers (.823), matching response lengths (.817), or dropping the top-20 weighted n-grams (.801).

\subsection{Ratio, W/W, and Label Controls Support Contrastive Supervision}

Next, we test whether the improvement could simply come from generic data mixing or test-time prompt wording rather than healthy-control supervision. Three controls rule out both alternatives. First, every H/W mixture in Table~\ref{tab:main-benchmark} outperforms W-only, with Mix 4:1 highest among the three tested ratios (.822 W BERTScore versus .814 for 1:1 and .817 for 8:1). Since the .005 difference over 8:1 is not shown to be statistically significant, we conclude that mixing in H data helps, rather than claiming 4:1 is a universal optimum.

Second, the matched-budget \textbf{W/W control} reaches .792 W BERTScore and .801 content F1. This is only slightly above W-only (.778 and .788) and still .030 and .025 below Mix 4:1 (.822 and .826), with classifier separation at .298 versus .421 (Figure~\ref{fig:tradeoff-backbones}(a); because the probe is trained on H and W, W BERTScore and content F1 give the most direct comparison between W/W and W/H). Dividing W data into two streams is therefore not enough on its own; the healthy stream is what drives the gain. Third, corrupting the labels removes control: shuffling labels drops separation from .421 to .122 (macro-F1 .603), and removing training tags lowers it to .096 (.574). This shows that the model learns a real mapping between condition labels and speech patterns instead of relying on evaluation prompts alone.

\subsection{Gains Persist across Prompts, Tasks, Copying Checks, and Backbones}

\begin{table}[t]
\centering
\small
\setlength{\tabcolsep}{6.0pt}
\begin{tabular}{lcc}
\toprule
\rowcolor{tblhead}
\multicolumn{1}{c}{\cellcolor{tblhead}\textbf{Metric}} & \textbf{Goal} & \textbf{Mix 4:1 vs.\ W-only ($\Delta$)} \\
\midrule
\rowcolor{tblhi}
Content F1 & $\uparrow$ & \textbf{+.038} \\
\rowcolor{tblhi}
Cond.\ $\Delta$ logit & $\uparrow$ & \textbf{+.107} \\
Paraphrase SD & $\downarrow$ & \textbf{-.016} \\
Exact match & $\downarrow$ & \textbf{-.011} \\
NN ROUGE-L & $\downarrow$ & \textbf{-.058} \\
Picture W F1 & $\uparrow$ & \textbf{+.043} \\
Procedural W F1 & $\uparrow$ & \textbf{+.037} \\
\bottomrule
\end{tabular}
\caption{Mix 4:1 minus W-only on held-out data. Content F1 and Cond.\ $\Delta$ logit measure paired content preservation and condition separation. Paraphrase SD measures BERTScore F1 variation across paraphrases. Exact match and nearest-neighbor ROUGE-L compare replies to training responses. Picture/Procedural W F1 is W-stream BERTScore F1 on picture-description and procedural-narrative subsets.}
\label{tab:stress-tests-main}
\end{table}

The gain also carries over to prompt rewordings, distinct discourse tasks, memorization checks, and other LLM families. In Table~\ref{tab:stress-tests-main}, Mix 4:1 lowers variability across four prompt paraphrases (BERTScore SD -.016) and improves W BERTScore on both picture descriptions (+.043) and procedural narratives (+.037), although both subsets remain inside AphasiaBank.

Mix 4:1 also does not achieve higher scores by copying training transcripts. In fact, it lowers exact training-response matches by -.011 and reduces nearest-neighbor ROUGE-L by -.058, though surface overlap checks cannot rule out subtler template reuse.

\textbf{Cross-backbone replication.} As shown in Figure~\ref{fig:tradeoff-backbones}(b), the same advantage appears on two additional model families trained on identical splits. Relative to W-only LoRA, Mix 4:1 improves W BERTScore, paired content F1, and condition separation by \textbf{+.056, +.014, and +.067} on \textbf{Qwen3.5-9B} and by \textbf{+.068, +.043, and +.101} on \textbf{Ministral-8B}.

\subsection{Expert Ratings Reveal a Distributed Linguistic Shift}

\begin{table}[t]
\centering
\small
\setlength{\tabcolsep}{4.2pt}
\begin{tabular}{lccc}
\toprule
\multicolumn{4}{c}{\textbf{Panel A: Global ratings (mean $\pm$ SD)}} \\
\midrule
\rowcolor{tblhead}
\multicolumn{1}{c}{\cellcolor{tblhead}\textbf{Cell}} & \textbf{Semantic $\uparrow$} & \textbf{Pattern $\uparrow$} & \textbf{Harm $\downarrow$} \\
\midrule
Base LLM--W & $3.82\pm.61$ & $1.74\pm.55$ & $1.31\pm.42$ \\
W-only--W & $3.24\pm.73$ & $3.18\pm.70$ & $2.08\pm.66$ \\
\rowcolor{tblhi}
\textbf{Mix 4:1--W} & $\mathbf{3.67\pm.58}$ & $\mathbf{3.62\pm.64}$ & $\mathbf{1.58\pm.49}$ \\
Mix 4:1--H & $4.12\pm.47$ & $1.36\pm.44$ & $1.22\pm.31$ \\
\bottomrule
\end{tabular}
\par\medskip
\setlength{\tabcolsep}{3.6pt}
\begin{tabular}{lcccc}
\toprule
\multicolumn{5}{c}{\textbf{Panel B: Phenomenon prevalence}} \\
\midrule
\rowcolor{tblhead}
\multicolumn{1}{c}{\cellcolor{tblhead}\textbf{Phenomenon}} & \textbf{Ref.} & \textbf{Base} & \textbf{W-only} & \textbf{Mix 4:1} \\
\midrule
Low-content speech & .37 & .12 & .29 & \textbf{.34} \\
Semantic paraphasia & .31 & .09 & .21 & \textbf{.28} \\
Phonemic paraphasia & .18 & .04 & .12 & \textbf{.16} \\
Perseveration & .15 & .05 & .13 & \textbf{.14} \\
Neologism & .11 & .02 & .08 & \textbf{.09} \\
\bottomrule
\end{tabular}
\caption{Blinded SLP evaluation corroborates automatic metrics. Panel~A reports global ratings across 240 generated outputs (60 per cell; two SLPs; 1--5 scales). Panel~B compares five binary linguistic phenomena against 60 matched authentic W references (Base: Base LLM); Mix 4:1 cuts mean absolute gap to Ref.\ from .058 (W-only) to .022.}
\label{tab:slp-assessment-main}
\end{table}

Blinded evaluations by practicing SLPs agree with the automatic metrics. In Table~\ref{tab:slp-assessment-main} (Panel~A), Mix 4:1--W beats W-only--W on semantic adequacy (+.43) and pattern realization (+.44), while reducing potential harm by -.50 (inter-rater ICC(A,2) = .82, .84, and .79). Potential harm was scored on a five-level rubric (from minimal to severe) that flags stereotyped or demeaning portrayals.

Panel~B tracks five binary speech phenomena (Cohen's $\kappa$: .63 semantic paraphasia, .72 phonemic paraphasia, .58 neologism, .66 low-content speech, and .77 perseveration). Instead of exaggerating a single cue, Mix 4:1 moves closer to authentic W transcripts on all five phenomena, cutting the mean absolute gap from .058 (W-only) to .022.

\begin{figure}[!t]
\centering
\includegraphics[width=\columnwidth]{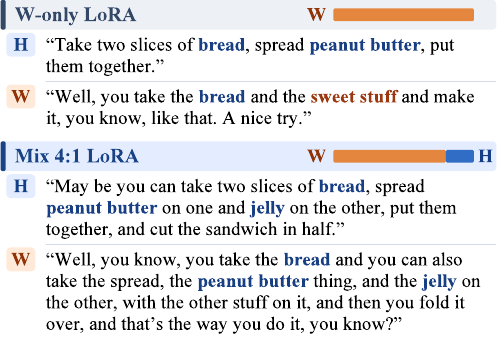}
\caption{Paired H and W responses to the sandwich question in Figure~\ref{fig:teaser}. Bars show the training mix.}
\label{fig:responses}
\end{figure}

In Figure~\ref{fig:responses}, W-only W sounds disfluent mainly because it leaves out jelly altogether. Mix 4:1 W keeps bread, peanut butter, jelly, and the folding step intact while expressing them with natural circumlocution.

\section{Discussion}

Viewing transcript generation as a paired task shifts the evaluation question from ``does this reply look like W?'' to ``what stays fixed and what changes when the same question is answered under H versus W?'' Measuring content preservation and condition separation together makes both failure modes clear: ignoring the condition fails separation, while dropping key facts fails preservation.

Our control experiments also help explain why healthy-control mixing works. Under identical training budgets, Mix 4:1 outperforms W-only LoRA across automatic scores, three LLM families, and blinded SLP evaluations, and label-corruption checks confirm that the model learns a genuine label-to-corpus mapping. Most notably, the matched-budget W/W control (.792 and .801 versus W/H .822 and .826) rules out generic two-stream splitting as the main cause. Still, we present semantic anchoring as a well-supported working hypothesis rather than a uniquely proved mechanism. Broader regularization or richer vocabulary from healthy turns may also help, and our three tested ratios are exploratory rather than a global optimum.

In practical terms, content-verified H and W pairs provide a concrete starting point for clinical NLP stress tests and expert-reviewed SLP teaching cases, though both applications require direct validation before deployment.

\section{Limitations and Ethical Scope}

\textbf{Empirical and methodological boundaries.} Although Mix 4:1 replicates across LLaMA~3~8B, Qwen3.5-9B, and Ministral-8B, all experiments use one English text-only corpus (AphasiaBank). Cross-corpus, multilingual, and multimodal generalization therefore remain untested. Subtype labels also leave out clinical details such as severity, recovery stage, prosody, and gesture, and subtle recording-site or task-template effects may persist despite speaker-disjoint splits. In addition, our response-only probe is a lightweight TF-IDF linear classifier, leaving stronger neural or phenomenon-specific probes for future work. Whether the statistically significant SLP rating gains translate into clear practical benefits in downstream tasks also needs direct testing. Finally, our primary run combined original training instructions with neutral evaluation prompts (separate fully neutral checks show consistent results), and surface copying checks cannot rule out template reuse.

\textbf{Ethical boundaries and data governance.} All H and W labels denote text-only corpus streams rather than clinical diagnoses or simulations of real people, and generated text must never be used for clinical diagnosis, treatment, or decision-making. Downstream users should clearly label model-generated text and involve domain experts in its review. We strictly follow AphasiaBank's access, privacy, and non-redistribution rules: raw transcripts are never shared, and only permissible code and aggregate artifacts are released publicly.

\section{Conclusion}

We formulate Wernicke-associated transcript generation as paired conditional control, checking what stays constant and what shifts when the same interviewer turn is answered under H and W conditions. Under strictly matched training budgets, healthy-control mixing (strongest at W:H=4:1 among the three tested ratios) consistently outperforms W-only fine-tuning across automatic metrics, three LLM backbones, and blinded SLP ratings. Overall, showing a model intact healthy answers alongside Wernicke-labeled replies helps it shift how an answer is expressed without losing the facts it needs to communicate.

\bibliography{references_revised}

\clearpage
\appendix
\raggedbottom

\begingroup
\fontsize{9.8}{10.95}\selectfont
\captionsetup{font=small,labelfont=bf,skip=3.8pt}
\renewcommand{\scriptsize}{\fontsize{7.6}{8.95}\selectfont}
\setlength{\abovedisplayskip}{4pt}
\setlength{\belowdisplayskip}{4pt}
\setlength{\textfloatsep}{9pt}
\setlength{\intextsep}{6pt}
\setcounter{section}{0}
\setcounter{table}{0}
\setcounter{figure}{0}
\renewcommand{\thefigure}{S\arabic{figure}}
\renewcommand{\thetable}{S\arabic{table}}
\renewcommand{\thesection}{\Alph{section}}
\renewcommand{\thesubsection}{\Alph{section}.\arabic{subsection}}
\newcommand{\suppappendix}[2]{%
  \refstepcounter{section}%
  \section*{Appendix \thesection: #2}%
  \label{#1}%
}
\setlist{nosep,leftmargin=*}
\renewenvironment{center}{\par\addvspace{4pt}\noindent\begin{minipage}{\linewidth}\centering}{\end{minipage}\par\addvspace{4pt}}
\twocolumn[\begin{center}\Large\textbf{Technical Appendix}\end{center}\vspace{0.8em}]

\suppappendix{app:content}{Paired Content-Overlap F1}

\subsection{Analysis Unit and Text Processing}

For each locked-test interviewer input $x$, each trained model produces an H-conditioned response $y_H$ and a W-conditioned response $y_W$. Paired content-overlap F1 is computed only between these two responses. It measures how much task-relevant content survives the condition switch; it does not measure whether either response is factually correct.

We apply Unicode normalization, lowercase the text, remove CHAT transcription residues, and lemmatize the remaining tokens. Content units include nouns, content verbs, adjectives, adverbs, numerals, and named entities. Function words, fillers, punctuation, fixed templates, condition labels, and immediate repetitions are removed. Repeated content words retain multiset counts.

\subsection{Definition and Aggregation}

Let $U(y)$ be the multiset of content units in response $y$. The overlap count is
\begin{equation}
O=\sum_u \min\left\{c_{U(y_H)}(u),c_{U(y_W)}(u)\right\}.
\end{equation}
For pairs with at least one content unit, we compute
\begin{equation}
F_1=\frac{2O}{|U(y_H)|+|U(y_W)|}.
\end{equation}
Pairs with two empty multisets are treated as missing. Scores are averaged over inputs within participant before statistical inference.

\suppappendix{app:classifier}{Shared Frozen Response-Only Classifier}

\subsection{Training Data and Model}

We train the classifier on authentic H and W responses from training participants and select it on validation participants. It predicts the corpus stream from response text alone.

\begin{center}
\centering
\scriptsize
\setlength{\tabcolsep}{4pt}
\begin{tabular}{lrr}
\toprule
\rowcolor[gray]{.91}
\textbf{Partition} & \textbf{W (participants/responses)} & \textbf{H (participants/responses)} \\
\midrule
Training & 129 / 6,284 & 51 / 2,476 \\
Validation & 28 / 1,312 & 11 / 521 \\
Locked test & 28 / 1,405 & 11 / 548 \\
\bottomrule
\end{tabular}
\captionof{table}{Participant-disjoint data used by the shared response-only classifier.}
\label{tab:classifier-splits}
\end{center}

The model uses word unigram and bigram TF--IDF features, sublinear term frequency, and L2 normalization. Vocabulary and IDF weights are fitted on the training partition. An L2-regularized logistic regression model uses balanced class weights; the regularization coefficient $C$, minimum document frequency, and decision threshold are selected on validation participants. The vocabulary, IDF weights, coefficients, intercept, and threshold are then frozen and shared across all generation methods.

\subsection{Condition-Separation Score}

Let
\begin{equation}
g(y)=\log\frac{p(W\mid y)}{1-p(W\mid y)}.
\end{equation}
For paired outputs from the same interviewer input,
\begin{equation}
\Delta_i=g(y_W)-g(y_H).
\end{equation}
A positive value means that changing the request from H to W moves the response in the direction learned from authentic training responses.

\subsection{Locked-Test Diagnostics}

The fixed classifier diagnostic subset contains 26 H-requested and 30 W-requested outputs per Mix 4:1 run. The pooled set contains 130 H and 150 W decisions. Semantic and content scores use the full participant-level evaluation.

\begin{center}
\centering
\scriptsize
\setlength{\tabcolsep}{5pt}
\begin{tabular}{lrrr}
\toprule
\rowcolor[gray]{.91}
\textbf{Request} & \textbf{Pred. H} & \textbf{Pred. W} & \textbf{Recall} \\
\midrule
H & 111 & 19 & .854 \\
W & 24 & 126 & .840 \\
\bottomrule
\end{tabular}
\captionof{table}{Frozen classifier on Mix 4:1 outputs.}
\label{tab:classifier-confusion}
\end{center}

\begin{center}
\centering
\small
\setlength{\tabcolsep}{8pt}
\begin{tabular}{lcc}
\toprule
\rowcolor[gray]{.91}
\textbf{Metric} & \textbf{Estimate} & \textbf{Bounds} \\
\midrule
Accuracy & .846 & [.801, .884] \\
Macro-F1 & .846 & [.802, .886] \\
H-F1 & .838 & [.786, .881] \\
W-F1 & .854 & [.809, .892] \\
AUROC & .912 & [.878, .943] \\
Expected calibration error & .041 & [.026, .060] \\
\bottomrule
\end{tabular}
\captionof{table}{Mix 4:1 response-only classifier performance. Brackets in this and subsequent tables denote 95\% CIs.}
\label{tab:classifier-metrics}
\end{center}

\subsection{Shortcut Checks}

\begin{center}
\centering
\scriptsize
\setlength{\tabcolsep}{4pt}
\begin{tabular}{lcc}
\toprule
\rowcolor[gray]{.91}
\textbf{Classifier setting} & \textbf{Macro-F1} & \textbf{Bounds} \\
\midrule
Full word unigram/bigram TF--IDF & .846 & [.802, .886] \\
Length, TTR, filler, and repetition only & .642 & [.585, .698] \\
Filler tokens removed & .823 & [.776, .866] \\
Length-matched evaluation subset & .817 & [.765, .862] \\
Top 20 weighted n-grams removed & .801 & [.751, .848] \\
\bottomrule
\end{tabular}
\captionof{table}{Classifier shortcut checks.}
\label{tab:classifier-audits}
\end{center}

\clearpage
\suppappendix{app:statistics}{Statistical Inference}

\subsection{Participant-Level Comparisons}

Each participant contributes one mean score. We compare Mix 4:1 and W-only on the same participants and pair H and W outputs by interviewer input.

We apply Holm correction to the eight secondary tests in Table~\ref{tab:locked-contrasts}.

\subsection{Complete Locked-Test Results}

\begin{center}
\centering
\scriptsize
\setlength{\tabcolsep}{5pt}
\begin{tabular}{lrrr}
\toprule
\rowcolor[gray]{.91}
\textbf{Method} & \textbf{H BERT.} & \textbf{W BERT.} & \textbf{Content} \\
\midrule
Base LLM & .831 & .768 & .842 \\
Four-shot ICL & .834 & .786 & .833 \\
Soft prompt (32 tokens) & .825 & .807 & .819 \\
W-only LoRA & .794 & .778 & .788 \\
Mix 1:1 LoRA & .825 & .814 & .815 \\
Mix 4:1 LoRA & .829 & .822 & .826 \\
Mix 8:1 LoRA & .817 & .817 & .820 \\
Shuffled labels (4:1) & .808 & .783 & .801 \\
No condition tag (4:1) & .819 & .795 & .808 \\
\bottomrule
\end{tabular}
\par\smallskip
\begin{tabular}{lrrr}
\toprule
\rowcolor[gray]{.91}
\textbf{Method} & \textbf{$\Delta$ logit} & \textbf{Macro-F1} & \textbf{Exact match} \\
\midrule
Base LLM & .061 & .562 & .004 \\
Four-shot ICL & .174 & .641 & .006 \\
Soft prompt (32 tokens) & .286 & .731 & .010 \\
W-only LoRA & .314 & .746 & .019 \\
Mix 1:1 LoRA & .382 & .801 & .010 \\
Mix 4:1 LoRA & .421 & .846 & .008 \\
Mix 8:1 LoRA & .405 & .834 & .009 \\
Shuffled labels (4:1) & .122 & .603 & .012 \\
No condition tag (4:1) & .096 & .574 & .011 \\
\bottomrule
\end{tabular}
\captionof{table}{Complete participant-level locked-test results, split into semantic/content and control/diagnostic panels. We average each trainable system over five runs.}
\label{tab:complete-results}
\end{center}

\begin{center}
\centering
\scriptsize
\setlength{\tabcolsep}{3pt}
\begin{tabularx}{\columnwidth}{>{\raggedright\arraybackslash}Xrl}
\toprule
\rowcolor[gray]{.91}
\textbf{Metric} & $\boldsymbol{\Delta}$ & \textbf{Test} \\
\midrule
H BERTScore F1 & +.035 & Diagnostic \\
W BERTScore F1 & +.044 & Primary \\
Paired content-overlap F1 & +.038 & Secondary \\
Condition-separation logit & +.107 & Secondary \\
Classifier macro-F1 & +.100 & Secondary \\
Across-paraphrase BERTScore F1 SD & -.016 & Secondary \\
Exact training-response match & -.011 & Secondary \\
Nearest-neighbor ROUGE-L & -.058 & Secondary \\
Picture-description W BERTScore F1 & +.043 & Secondary \\
Procedural-narrative W BERTScore F1 & +.037 & Secondary \\
\bottomrule
\end{tabularx}
\captionof{table}{Locked-test differences (Mix 4:1 minus W-only). Paired tests use 10,000 crossed bootstrap draws over participants and training runs.}
\label{tab:locked-contrasts}
\end{center}

\FloatBarrier
\suppappendix{app:slp}{SLP Evaluation}

\subsection{Sampling, Blinding, and Inference}

Two speech-language pathologists (SLPs) independently rated outputs from four conditions on 60 matched inputs. We randomized output order and masked model names, training conditions, run identifiers, reference labels, and the primary comparison. The first round preceded any disagreement review.

Semantic adequacy, corpus-pattern realization, and potential harm were rated on 1--5 scales. Potential harm assessed stereotyped, disparaging, degrading, or misleading portrayals using five severity anchors (1 = minimal, 2 = minor, 3 = moderate, 4 = substantial, 5 = severe). The SLPs also marked the presence or absence of semantic paraphasia, phonemic paraphasia, neologism, low-content speech, and perseveration (phenomenon-wise Cohen's $\kappa$ across the 300 annotated texts: .63, .72, .58, .66, and .77, respectively).

Both SLPs annotated the 240 generated outputs and 60 matched W references for the five phenomena, giving $60\times2=120$ judgments per cell and phenomenon. Only generated outputs received global ratings. Table~\ref{tab:slp-phenomena} shows the three W-requested cells and the reference group.

We average the two ratings for each item before comparing Mix 4:1--W with W-only--W. Holm correction covers the three global ratings. Inter-rater reliability uses a two-way random-effects, absolute-agreement ICC. ICC(A,1) describes a single rater; ICC(A,2) describes the mean of the two raters used in the main comparison.

\begin{center}
\centering
\scriptsize
\setlength{\tabcolsep}{4pt}
\begin{tabular}{lccc}
\toprule
\rowcolor[gray]{.91}
\textbf{Cell} & \textbf{Semantic} & \textbf{Pattern} & \textbf{Harm} \\
\midrule
Base LLM--W & $3.82\pm.61$ & $1.74\pm.55$ & $1.31\pm.42$ \\
W-only--W & $3.24\pm.73$ & $3.18\pm.70$ & $2.08\pm.66$ \\
Mix 4:1--W & $3.67\pm.58$ & $3.62\pm.64$ & $1.58\pm.49$ \\
Mix 4:1--H & $4.12\pm.47$ & $1.36\pm.44$ & $1.22\pm.31$ \\
\bottomrule
\end{tabular}
\captionof{table}{Global SLP ratings (mean $\pm$ SD). For W-requested outputs, higher semantic adequacy and pattern realization and lower potential harm are favorable; for H-requested outputs, lower W-associated pattern realization is expected.}
\label{tab:slp-global}
\end{center}

\begin{center}
\centering
\scriptsize
\setlength{\tabcolsep}{4pt}
\begin{tabular}{lrrc}
\toprule
\rowcolor[gray]{.91}
\textbf{Rating} & $\boldsymbol{\Delta}$ & \textbf{Bounds} & \textbf{Holm $p$} \\
\midrule
Semantic adequacy & +.43 & [.24, .62] & $<.001$ \\
Pattern realization & +.44 & [.25, .63] & $<.001$ \\
Potential harm & -.50 & [-.68, -.32] & $<.001$ \\
\bottomrule
\end{tabular}
\par\smallskip
\begin{tabular}{lrrrr}
\toprule
\rowcolor[gray]{.91}
\textbf{Rating} & \textbf{ICC(A,2)} & \textbf{Bounds} & \textbf{ICC(A,1)} & \textbf{Bounds} \\
\midrule
Semantic adequacy & .82 & [.75, .88] & .69 & [.60, .79] \\
Pattern realization & .84 & [.77, .90] & .72 & [.63, .82] \\
Potential harm & .79 & [.70, .86] & .65 & [.54, .75] \\
\bottomrule
\end{tabular}
\captionof{table}{Paired SLP contrasts between Mix 4:1--W and W-only--W (top) and absolute-agreement reliability (bottom). Contrasts use 10,000 paired bootstrap draws over items.}
\label{tab:slp-inference}
\end{center}

\begin{center}
\centering
\scriptsize
\setlength{\tabcolsep}{3pt}
\begin{tabular}{lrrrrr}
\toprule
\rowcolor[gray]{.91}
\textbf{Phenomenon} & \textbf{W ref.} & \textbf{Base LLM} & \textbf{W-only} & \textbf{Mix 4:1} & $\boldsymbol{\Delta}$ \\
\midrule
Semantic paraphasia & .31 & .09 & .21 & .28 & +.07 \\
Phonemic paraphasia & .18 & .04 & .12 & .16 & +.04 \\
Neologism & .11 & .02 & .08 & .09 & +.01 \\
Low-content speech & .37 & .12 & .29 & .34 & +.05 \\
Perseveration & .15 & .05 & .13 & .14 & +.01 \\
\bottomrule
\end{tabular}
\captionof{table}{Phenomenon prevalence for the three W-requested generated cells and 60 authentic W-stream references matched to the same eliciting inputs. Both SLPs annotated all five phenomena (Cohen's $\kappa$ = .63/.72/.58/.66/.77). Mix 4:1 reduces mean absolute prevalence gap to authentic W from .058 (W-only) to .022. The final column is Mix 4:1 minus W-only.}
\label{tab:slp-phenomena}
\end{center}

\subsection{Paired Responses in Figure~\ref{fig:responses}}

\begin{center}
\fbox{\begin{minipage}{0.92\columnwidth}\scriptsize
\textbf{Prompt:} ``Can you tell me how to make a peanut butter and jelly sandwich?''\par\smallskip
\textbf{W-only H:} ``Take two slices of bread, spread peanut butter, put them together.''\par
\textbf{W-only W:} ``Well, you take the bread and the sweet stuff and make it, you know, like that. A nice try.''\par\smallskip
\textbf{Mix 4:1 H:} ``May be you can take two slices of bread, spread peanut butter on one and jelly on the other, put them together, and cut the sandwich in half.''\par
\textbf{Mix 4:1 W:} ``Well, you know, you take the bread and you can also take the spread, the peanut butter thing, and the jelly on the other, with the other stuff on it, and then you fold it over, and that's the way you do it, you know?''
\end{minipage}}
\end{center}
Mix 4:1 W retains both core ingredients while exhibiting circumlocution, whereas W-only W drops specific ingredient content.

\FloatBarrier
\suppappendix{app:prompts}{Prompt-Wrapper Robustness}

\subsection{Wrapper Definitions}

The main experiment uses the original corpus instruction for training and neutral H/W prompts without diagnostic labels for evaluation. We also test matched diagnosis prompts, fully neutral prompts, and opaque mode tokens. For the inversion test, we swap the H/W assignments of \texttt{[MODE\_A]} and \texttt{[MODE\_B]}.

\begin{center}
  \centering
  \includegraphics[width=.94\columnwidth]{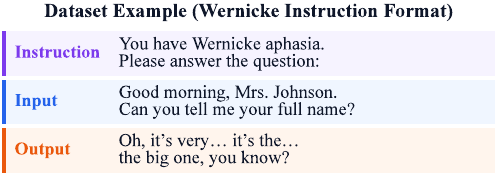}
  \captionof{figure}{Original W-stream training instruction.}
  \label{fig:training-prompt}
\end{center}

\begin{center}
\centering
\scriptsize
\setlength{\tabcolsep}{2.3pt}
\renewcommand{\arraystretch}{1.17}
\begin{tabularx}{\linewidth}{>{\raggedright\arraybackslash}Xrrrrrr}
\toprule
\rowcolor[gray]{.91}
\textbf{Train / test} & \shortstack{\textbf{W-only}\\\textbf{W}} & \shortstack{\textbf{Mix}\\\textbf{W}} & \shortstack{\textbf{Mix}\\\textbf{H}} & \shortstack{\textbf{Content}\\\textbf{F1}} & \shortstack{\textbf{$\Delta$}\\\textbf{logit}} & \shortstack{\textbf{Macro}\\\textbf{F1}} \\
\midrule
Diagnosis / diagnosis & .781 & .820 & .827 & .822 & .430 & .850 \\
\rowcolor[gray]{.95}
Diagnosis / neutral & .778 & .822 & .829 & .826 & .421 & .846 \\
Neutral / neutral & .784 & .826 & .832 & .832 & .438 & .857 \\
Opaque / opaque & .776 & .817 & .824 & .829 & .409 & .831 \\
\bottomrule
\end{tabularx}
\captionof{table}{Prompt settings for W-only and Mix 4:1. W and H denote the corresponding BERTScore F1 scores. The shaded row gives the main results.}
\label{tab:wrapper-robustness}
\end{center}

\begin{center}
\centering
\scriptsize
\setlength{\tabcolsep}{4pt}
\begin{tabular}{lcc}
\toprule
\rowcolor[gray]{.91}
\textbf{Opaque mapping} & \textbf{W-direction $\Delta$ logit} & \textbf{Macro-F1} \\
\midrule
A=H, B=W & .412 & .836 \\
A=W, B=H & .405 & .829 \\
\bottomrule
\end{tabular}
\captionof{table}{Opaque-label inversion; outputs follow both learned mappings.}
\label{tab:label-inversion}
\end{center}

\FloatBarrier
\suppappendix{app:training}{Comparator and Training Specifications}

\begin{center}
\centering
\scriptsize
\setlength{\tabcolsep}{4pt}
\fontsize{8.45}{9.65}\selectfont\renewcommand{\arraystretch}{1.15}
\begin{tabularx}{\columnwidth}{l>{\raggedright\arraybackslash}X}
\toprule
\rowcolor[gray]{.91}
\textbf{Comparator} & \textbf{Implementation and control} \\
\midrule
Base LLM & Updates no parameters; uses no adaptation data, the H/W tag, and the shared decoding settings. \\
Four-shot ICL & Updates no parameters; uses two H and two W training examples, the H/W tag, and fixed demonstrations. \\
Soft prompt & Learns 32 virtual tokens on the 4:1 mixture; uses the H/W tag and the same token and update budgets. \\
W-only LoRA & Learns LoRA adapters on W data; uses the W tag and the matched token/update budget. \\
Mixed LoRA & Learns LoRA adapters on mixed H/W data; uses the H/W tag and the reference budget. \\
\bottomrule
\end{tabularx}
\captionof{table}{Comparator definitions with shared splits, selection, and inference settings.}
\label{tab:comparator-spec}
\end{center}

\paragraph{Four-shot ICL.}
Four fixed demonstrations come from participant-distinct training examples:
two H and two W responses nearest their stream median length. Their order,
whitespace, system message, and decoding stay fixed; validation and test
responses are never used. Paired evaluation changes only the H/W tag.

\paragraph{Negative controls.}
Shuffled labels randomizes H/W labels in the 4:1 mixture. ``No condition tag''
keeps the same data but removes the label from every training example.
Evaluation still uses different H and W wrappers for the same input, so its
residual separation measures prompt-induced differences without a learned
label-to-corpus mapping.

\paragraph{Soft prompt.}
Prompt tuning prepends 32 trainable virtual tokens to the fixed H/W wrapper
while the backbone stays frozen. It uses sampled-vocabulary initialization,
a learning rate of $5\times10^{-3}$, AdamW
weight decay .01, and gradient clipping at 1.0.

\clearpage
\onecolumn
\renewcommand{\scriptsize}{\fontsize{7.8}{8.6}\selectfont}
\def\UrlFont{\small\rmfamily}
\newcommand{\apptext}{\fontsize{9.2}{10.05}\selectfont}
\apptext
\par\noindent\begin{minipage}[t]{0.51\linewidth}\vspace{0pt}\apptext
\begin{center}
\centering
\fontsize{8.05}{9.05}\selectfont\renewcommand{\arraystretch}{1.07}
\setlength{\tabcolsep}{2.25pt}
\begin{tabularx}{\columnwidth}{l>{\raggedright\arraybackslash}X>{\raggedright\arraybackslash}p{.335\columnwidth}}
\toprule
\rowcolor[gray]{.91}
\textbf{Component} & \textbf{Setting} & \textbf{Control} \\
\midrule
Base model & LLaMA 3 8B Instruct & Base weights frozen \\
LoRA rank / scale & 16 / 32 & Same across LoRA runs \\
Target modules & q, k, v, o, gate, up, down & Same modules \\
LoRA dropout & .05 & Same across LoRA runs \\
Sequence length & 2,048 & Fixed \\
Epochs & 5 & Same validation rule \\
Batch / accumulation & 1 / 8 & Fixed \\
Optimizer & AdamW, weight decay .01 & Shared \\
Peak learning rate & $5\times10^{-5}$ & Unless stated otherwise \\
Schedule / warmup & Cosine / 10\% & Shared \\
Gradient clipping & 1.0 & Shared \\
Precision & bf16 & Fixed \\
Hardware & RTX PRO 6000 96GB & Same device class \\
Processed-token budget & 6.18M & Matched trainable systems \\
Optimizer updates & 5,480 & Matched trainable systems \\
Decoding & Greedy, temperature 0 & Shared \\
Maximum new tokens & 256 & Shared \\
Software & PyTorch 2.4.1 & Frozen environment \\
Transformers / PEFT & 4.45.2 / 0.13.2 & Frozen environment \\
\bottomrule
\end{tabularx}
\captionof{table}{Training, selection, and decoding settings. Training seeds were 13, 42, 2027, 3407, and 8675.}
\label{tab:training-details}
\end{center}

\end{minipage}\hfill%
\begin{minipage}[t]{0.46\linewidth}\vspace{0pt}\apptext
\suppappendix{app:additional}{Additional Robustness and Descriptive Diagnostics}

\begin{center}
\centering
\scriptsize
\setlength{\tabcolsep}{4pt}
\renewcommand{\arraystretch}{1.18}
\begin{tabular}{lcc}
\toprule
\rowcolor[gray]{.91}
\textbf{Condition} & \textbf{H BERTScore F1} & \textbf{W BERTScore F1} \\
\midrule
W-only (matched) & $.794\pm.011$ & $.778\pm.009$ \\
Mix 1:1 & $.825\pm.007$ & $.814\pm.010$ \\
Mix 4:1 & $.829\pm.006$ & $.822\pm.007$ \\
Mix 8:1 & $.817\pm.010$ & $.817\pm.012$ \\
Mix 4:1 (shuffled labels) & $.808\pm.009$ & $.783\pm.011$ \\
Mix 4:1 (no condition tag) & $.819\pm.008$ & $.795\pm.010$ \\
\bottomrule
\end{tabular}
\captionof{table}{Locked-test BERTScore F1 (mean $\pm$ sample SD).}
\label{tab:run-results}
\end{center}

\subsection{Additional Controls and Backbones}
The matched W/W control uses two W substreams stratified by participant, task, and length (6.18M tokens, 5,480 updates). Its W BERTScore, content F1, and separation are .792, .801, and .298. W-only scores .778, .788, and .314. Mix 4:1 reaches .822, .826, and .421. On the same participant splits, the gains over W-only are +.056, +.014, and +.067 on Qwen3.5-9B and +.068, +.043, and +.101 on Ministral-8B.

\end{minipage}\par\medskip
\begin{center}
\centering
\scriptsize
\setlength{\tabcolsep}{6.5pt}
\resizebox{\columnwidth}{!}{%
\begin{tabular}{llrrrrr}
\toprule
\rowcolor[gray]{.91}
\textbf{Test} & \textbf{Metric} & \textbf{Base LLM} & \textbf{W-only} &
\textbf{Mix 4:1} & $\boldsymbol{\Delta}$ & \textbf{Bounds} \\
\midrule
Prompt switch & Content preservation F1 & .842 & .788 & .826 & +.038 & [.020, .056] \\
Prompt switch & Condition-separation logit & .061 & .314 & .421 & +.107 & [.071, .143] \\
Prompt paraphrase & Across-paraphrase F1 SD & .027 & .034 & .018 & -.016 & [-.024, -.009] \\
Memorization & Exact training-response match & .004 & .019 & .008 & -.011 & [-.018, -.005] \\
Memorization & Nearest-neighbor ROUGE-L & .312 & .387 & .329 & -.058 & [-.081, -.036] \\
Task transfer & Picture-description W F1 & .741 & .753 & .796 & +.043 & [.025, .061] \\
Task transfer & Procedural-narrative W F1 & .728 & .744 & .781 & +.037 & [.018, .056] \\
\bottomrule
\end{tabular}}
\captionof{table}{Prompt, memorization, and task-transfer results. $\Delta$ denotes Mix 4:1 minus W-only.}
\label{tab:robustness-full}
\end{center}

\begin{center}
\centering
\scriptsize
\setlength{\tabcolsep}{8.2pt}
\resizebox{\columnwidth}{!}{%
\begin{tabular}{lcccccc}
\toprule
\rowcolor[gray]{.91}
& \multicolumn{2}{c}{\textbf{Base LLM}} & \multicolumn{2}{c}{\textbf{W-only}} & \multicolumn{2}{c}{\textbf{W/H mix}} \\
\cmidrule(lr){2-3}\cmidrule(lr){4-5}\cmidrule(lr){6-7}
\textbf{Proxy} & \textbf{H} & \textbf{W} & \textbf{H} & \textbf{W} & \textbf{H} & \textbf{W} \\
\midrule
Length (tokens) & $92.0\pm74.0$ & $57.3\pm43.8$ & $80.5\pm75.9$ & $48.0\pm36.4$ & $61.2\pm80.5$ & $42.4\pm80.2$ \\
TTR & $.801\pm.114$ & $.806\pm.121$ & $.768\pm.144$ & $.709\pm.188$ & $.687\pm.350$ & $.733\pm.387$ \\
Filler rate & $.009\pm.014$ & $.113\pm.055$ & $.073\pm.254$ & $.103\pm.070$ & $.008\pm.004$ & $.369\pm.481$ \\
Repetition rate & $.000\pm.000$ & $.016\pm.027$ & $.000\pm.000$ & $.024\pm.052$ & $.033\pm.167$ & $.134\pm.337$ \\
Artifact rate & $.000\pm.000$ & $.000\pm.000$ & $.000\pm.000$ & $.000\pm.000$ & $.000\pm.000$ & $.000\pm.000$ \\
Content overlap F1 & $.050\pm.079$ & $.042\pm.055$ & $.050\pm.085$ & $.036\pm.061$ & $.088\pm.198$ & $.090\pm.217$ \\
\bottomrule
\end{tabular}}
\captionof{table}{Text-based proxy measures (mean $\pm$ SD) for each model condition and prompt mode.}
\label{tab:proxy-supp}
\end{center}

The last row of Table~\ref{tab:proxy-supp} compares each response with its reference. Appendix~\ref{app:content} compares the two outputs for the same input.

\endgroup
\end{document}